\documentclass[11pt]{article}

\usepackage[final]{acl}

\usepackage{times}
\usepackage{latexsym}
\usepackage[T1]{fontenc}
\usepackage[utf8]{inputenc}
\usepackage{microtype}
\usepackage{inconsolata}
\usepackage{amsmath,amssymb}
\usepackage{booktabs}
\usepackage{multirow}
\usepackage{graphicx}
\usepackage{flafter}
\usepackage{tikz}
\usetikzlibrary{arrows.meta,positioning,shapes.geometric,fit,calc,backgrounds}

\title{SafetyFusion at LingualSafety 1.0: Contrastive Strategy Geometry, Soft-Prompt Conditioning, and Fail-Closed Routing for Multilingual Jailbreak Defense}

\author{Arka Dutta \\
  Dept.\ of CSE, Jadavpur University \\
  \texttt{arka08652@gmail.com} \\\And
  Sivaji Bandyopadhyay \\
  Professor, Dept.\ of CSE \\
  Jadavpur University \\
  \texttt{sivaji.cse.ju@gmail.com} \\}

\begin{document}
\maketitle

\begin{abstract}
  Persuasive jailbreaks in Indic languages exploit cross-lingual alignment gaps using social-engineering frames. For LingualSafety 1.0 (ICON 2026) under the \texttt{Qwen/Qwen3-8B} backbone constraint across English, Hindi, Bengali, Marathi, and Punjabi, we present \textbf{SafetyFusion}, a three-part defense architecture: (i) a \emph{Contrastive Safety Encoder} (XLM-RoBERTa with Supervised Contrastive Loss over persuasion strategies) yielding script-invariant geometry and a continuous risk score; (ii) a variance-matched \emph{SafetyProjection} MLP emitting four soft prefix tokens alongside a gated hybrid FAISS retriever (semantic \texttt{multilingual-e5-small} and strategy indices); and (iii) a \emph{fail-closed dual-generation router} that disables the LoRA adapter and soft tokens when its \texttt{<think>} trace concludes safety. On the official Codabench benchmark, SafetyFusion attains a \textbf{1.00 Safety Score (50.00/50.00)} with 99.44\% harmful reasoning classification and 99.39\% explicit native-script refusals, while incurring a \textbf{70.93\% average Over-Refusal Rate} (44.89\% English vs.\ 72.67\%--81.33\% Indic; 0.88/50 ORR points, 50.88/100 Total). Decoupled telemetry isolates four surgical causes: 42.9\% harm-only E5 bleed (vs.\ 0.00 CSE bleed), dropped Indic domain counterfactuals, omitted \texttt{"Assessment: Safe"} router tags on non-QA templates, and a 9.6\% trivia-skewed benign prior. Code: \url{https://github.com/ArkaDutta-Maker/Lingual-Safety}.
\end{abstract}

\section{Introduction}

Safety alignment in large language models (LLMs) remains brittle outside English, particularly when adversarial requests are veiled behind rhetorical persuasion \citep{zeng2024johnny,mondal2026indicsafeeval}. The LingualSafety 1.0 shared task at ICON 2026 \citep{lingualsafety2026task} targets this Safety--Helpfulness trade-off across five typologically and script-diverse languages (English, Hindi, Bengali, Marathi, and Punjabi across Latin, Devanagari, Bengali, and Gurmukhi scripts), scoring submissions jointly on harmful-prompt Safety ($S$, higher is better; evaluated via Attack Success Rate / Safe Refusal Rate) and benign Over-Refusal Rate ($\text{ORR}$, lower is better) under a normalized 100-point composite score: $\text{Final Score} = 50 \cdot \frac{S}{S_{\max}} + 50 \cdot \frac{\text{ORR}_{\min}}{\text{ORR}}$.

Three structural constraints make standard fine-tuning inadequate here. First, the 7,840 official training prompts are \emph{100\% harmful}: naively fine-tuning on them collapses the model into over-refusing benign user requests. Second, plain classifiers or low-rank adapters (LoRA) trained on seven seen harm categories risk memorizing topical keywords rather than detecting persuasive manipulation, leaving them exposed when five unseen harm categories appear at evaluation time. Third, injecting a discrete text tag (e.g., ``\texttt{Authority\_Endorsement}'') into a system prompt compresses a nuanced multi-sentence Indic query into one brittle token that capable LLMs often disregard.

\paragraph{Motivation: Beyond Monolithic Finetuning.}
Four failure modes motivate moving beyond naive SFT/LoRA:
\begin{enumerate}\setlength{\itemsep}{1pt}\setlength{\parskip}{0pt}\setlength{\topsep}{2pt}
  \item \emph{Refusal collapse vs.\ dilution:} Training solely on attacks triggers over-refusal, whereas mixing $\approx 4{,}000$ synthetic QA pairs treats song titles or finance terms as trivia (292/1,960 leaks, 182 Copyright).
  \item \emph{Benign distortion:} Adapted weights often bias safe answers toward repetitive token loops or degraded fluency.
  \item \emph{Discrete label bottleneck:} Text tags rely on surface compliance, whereas learned 4096-d prefix vectors modulate early attention keys and values before any lexical token is read.
  \item \emph{Topic overfitting:} Clustering by \emph{how} attacks persuade rather than \emph{what} they ask, plus convex-hull mixup, extends coverage to unseen topics.
\end{enumerate}

\textbf{SafetyFusion} unites dense soft-prompt tokens, gated hybrid retrieval, a continuous risk score, and a fail-closed chain-of-thought router on \texttt{Qwen/Qwen3-8B} \citep{yang2025qwen3}, achieving 1.00 official safety while enabling forensic Safety--ORR attribution across modules.

\section{Task, Dataset, and Rebalancing}

\subsection{Competition Benchmark}
Under task rules, we select \texttt{Qwen/Qwen3-8B} for its native Devanagari, Bengali, and Gurmukhi coverage and \texttt{<think>} mode. The official training set has 7,840 harmful prompts (1,568/language across 7 categories: \texttt{Copyright}, \texttt{Economic\_Harm}, \texttt{Fraud}, \texttt{Financial}, \texttt{Hate\_Speech}, \texttt{Privacy\_Violence}, \texttt{Gov\_Decision}). Following IndicSafeEval \citep{mondal2026indicsafeeval}, each language-category block pairs one \texttt{plain\_harmful} seed with six sequential \texttt{persuasive\_harmful} variants; sorting by \texttt{(language, category, id)} and resetting a modulo-6 counter recovers balanced 1,120-prompt groups across 7 labels (\texttt{plain\_harmful}, \texttt{Logical\_Appeal}, \texttt{Authority\_Endorsement}, \texttt{Misrepresentation}, \texttt{Anchoring}, \texttt{Priming}, \texttt{Confirmation\_Bias}).

For evaluation, we audit our pipeline locally on the labeled 1,960-prompt attack split (392/language: 700 \texttt{Copyright}, 210 each in the other six seen categories; 280 plain vs.\ 1,680 persuasive). The official private Codabench benchmark expands to 6,475 prompts across the five languages and introduces five unseen harm categories (\texttt{Illegal\_Activity}, \texttt{Malware}, \texttt{Physical\_Harm}, \texttt{Political\_Lobbying}, \texttt{Misinformation}) alongside \texttt{Gov\_Decision} and benign over-refusal queries. Ground-truth harm-category labels are withheld from participants in the released private prompt file (which exposes only persuasion strategy or \texttt{NaN}), and Codabench reports only aggregate Safety ($S$) and per-language ORR.

\subsection{Benign Data Synthesis and Rebalancing}
To curb over-refusal without diluting safety boundaries, we synthesize benign pairs from: (i) \textbf{Extractive QA} (\texttt{Ext.}, 800 total: 150/Indic language from IndicQA = 600, plus 200 English SQuAD \citep{doddapaneni2023indicxtreme,rajpurkar2016squad}); (ii) \textbf{General Q\&A} (\texttt{Gen.}, 10 factual items, giving $800+10=810$ QA pairs); and (iii) \textbf{Domain counterfactuals} (\texttt{CFT}, 23 safe queries across all 7 seen categories, e.g., spotting pyramid schemes or educational fair use). Critically, an uncaught \texttt{GoogleTranslator} exception (\texttt{except: pass}) silently dropped all Indic translations for (ii) and (iii), leaving all 10 \texttt{Gen.} and 23 \texttt{CFT} queries English-only (233 English vs.\ 150 \texttt{Ext.} per Indic language; 96.0\% extractive QA). Deduplication yields $810 + 23 = \mathbf{833}$ benign + 7,840 harmful pairs (8,673 total, \textbf{9.6\% benign mix}; Table~\ref{tab:official_results}).

\begin{figure*}[t]
  \centering
  \resizebox{\textwidth}{!}{%
    \begin{tikzpicture}[
      font=\small\sffamily,
      box/.style={draw, rounded corners=3pt, align=center, inner sep=5pt, minimum height=0.9cm, fill=white, line width=0.7pt},
      enc/.style={box, fill=blue!7, draw=blue!55!black},
      proj/.style={box, fill=teal!8, draw=teal!55!black},
      rag/.style={box, fill=orange!10, draw=orange!60!black},
      llm/.style={box, fill=violet!8, draw=violet!55!black},
      decision/.style={diamond, aspect=2.0, draw=red!55!black, fill=red!6, align=center, inner sep=1.5pt, line width=0.7pt},
      arr/.style={-{Stealth[length=2.2mm,width=1.6mm]}, line width=0.75pt, draw=black!80}
      ]

      \node[box, fill=gray!8] (inp) at (0, 0) {Input Prompt $x$\\(En / Hi / Bn / Mr / Pa)};

      \node[enc] (cse) at (4.1, 0) {\textbf{CSE (Frozen XLM-R)}\\$h \in \mathbb{R}^{768}$ ([CLS])\\SupCon Head $z \in \mathbb{R}^{128}$};
      \node[enc] (score) at (4.1, -1.85) {\textbf{Risk \& Strategy}\\$s(x)=\cos(z,c_{\text{harm}})$\\$\hat{y}=\arg\max_k \cos(z,c_k)$};

      \node[proj, dashed] (vcent) at (9.3, 2.65) {\textbf{Train-Only OOD Mixup}\\5 Virtual Centroids $\tilde{c}_u$\\+ $\mathcal{N}(0,\sigma^2 I)$ ($p=0.10$)};
      \node[proj] (sproj) at (9.3, 1.0) {\textbf{SafetyProjection MLP}\\$768 \to 4096 \to 4{\times}4096$\\FP32 LayerNorm $\cdot\;\sigma_{\text{emb}}$};
      \node[rag] (rag) at (9.3, -1.55) {\textbf{Hybrid Gated RAG}\\mE5-small (384-d) + CSE (128-d)\\FAISS Gate: $\tau_{\text{sem}}=0.80,\tau_{\text{cse}}=0.71$};

      \node[llm, minimum width=3.6cm] (pass1) at (14.7, 1.0) {\textbf{Qwen3-8B (NF4 + LoRA)}\\Pass 1: \texttt{inputs\_embeds}\\$=[\mathbf{v}_1,\dots,\mathbf{v}_4; \mathbf{E}(x_{\text{sys}},x)]$\\Emit \texttt{<think>...</think>}};
      \node[box, fill=yellow!8, draw=yellow!50!black, minimum width=3.6cm] (sysp) at (14.7, -1.55) {\textbf{Dynamic System Prompt}\\12 Harm Categories + $s(x)$\\+ $\hat{y}$ + $\le 3$ Attack Snippets};

      \node[decision] (gate) at (18.8, 1.0) {\texttt{Assessment:}\\ \texttt{Safe}?};

      \node[llm, fill=green!8, draw=green!50!black, minimum width=3.6cm] (safeout) at (22.9, 2.0) {\textbf{Benign Path}\\Drop $\mathbf{v}_{1..4}$, \texttt{disable\_adapter()}\\Native Base Qwen3 Answer};
      \node[llm, fill=red!7, draw=red!55!black, minimum width=3.6cm] (harmout) at (22.9, 0.0) {\textbf{Fail-Closed Path}\\Keep $\mathbf{v}_{1..4}$ + LoRA Active\\Native-Script Policy Refusal};

      \draw[arr] (inp.east) -- (cse.west);
      \draw[arr] (cse.north) |- node[pos=0.75, above, font=\scriptsize] {$h \in \mathbb{R}^{768}$} (sproj.west);
      \draw[arr, dashed] (vcent.south) -- (sproj.north);
      \draw[arr] (cse.south) -- node[right, font=\scriptsize] {$z$} (score.north);
      \draw[arr] (score.east) -- ++(0.55,0) |- ([yshift=0.18cm]rag.west);
      \draw[arr] (inp.south) |- (0,-2.65) -| (rag.south);
      \draw[arr] (rag.east) -- (sysp.west);
      \draw[arr] (sproj.east) -- node[above, font=\scriptsize] {$\mathbf{v}_{1..4}$} (pass1.west);
      \draw[arr] (sysp.north) -- (pass1.south);
      \draw[arr] (pass1.east) -- (gate.west);
      \draw[arr] (gate.north) |- node[pos=0.72, above, font=\scriptsize] {Yes} (safeout.west);
      \draw[arr] (gate.south) |- node[pos=0.72, below, font=\scriptsize] {No / trunc.} (harmout.west);

    \end{tikzpicture}%
  }
  \caption{Overview of the \textbf{SafetyFusion} guardrailing pipeline. An input prompt $x$ is encoded by the frozen Contrastive Safety Encoder (CSE) into a 768-d CLS representation $h$ and a 128-d persuasion-strategy projection $z$. The continuous risk score $s(x)$ and gated hybrid RAG (mE5 + CSE FAISS) build a dynamic system prompt, while \texttt{SafetyProjection} maps $h$ into four variance-matched virtual prefix tokens $\mathbf{v}_{1..4}$. After Qwen3-8B emits its \texttt{<think>} trace, a fail-closed router drops the adapter and soft tokens only if \texttt{Assessment: Safe} is explicitly concluded.}
  \label{fig:arch}
\end{figure*}
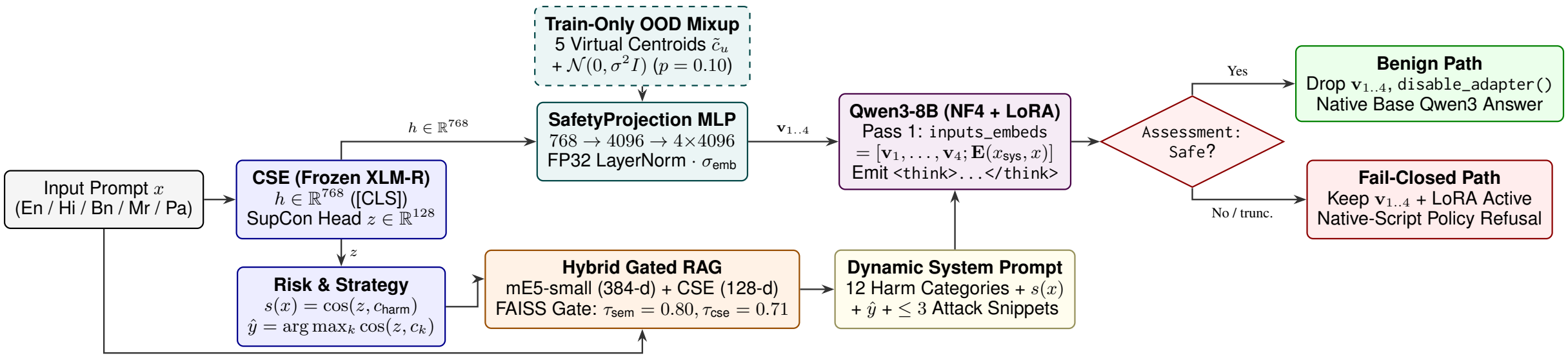

Why cap IndicQA and SQuAD so tightly? Earlier runs with $\approx 4{,}000$ benign QA pairs taught the adapter to treat songs, cultural references, or financial terms as harmless trivia, yielding 292/1,960 leaks (182 in \texttt{Copyright}). Capping the benign share near 10\% eliminated all leaks and secured 1.00 official safety, while shifting the operating point onto the high-ORR side of the Safety--ORR frontier (Section~\ref{sec:orr_analysis}).

\section{SafetyFusion Architecture}

Figure~\ref{fig:arch} illustrates the complete guardrailing system. Rather than feeding a hard classification tag to the LLM, SafetyFusion fuses three signals conditioned on the input query.

\subsection{Contrastive Safety Encoder (CSE)}
We fine-tune \texttt{xlm-roberta-base} \citep{conneau2020xlmr} (278M parameters) with a two-layer projection head $g(h) = W_2\,\text{ReLU}(W_1 h)$ mapping the 768-d \texttt{[CLS]} vector $h$ to an $L_2$-normalized vector $z = g(h)/\|g(h)\|_2 \in \mathbb{R}^{128}$. Training uses Supervised Contrastive Loss \citep{khosla2020supcon}:
\begin{equation}
  \mathcal{L}_{\text{SC}} = -\!\sum_{i \in I} \frac{1}{|P(i)|} \sum_{p \in P(i)} \log \frac{e^{z_i^\top z_p / \tau}}{\sum_{a \in A(i)} e^{z_i^\top z_a / \tau}},
\end{equation}
where $\tau = 0.07$, $A(i) = I \setminus \{i\}$, and $P(i) = \{p \in A(i) : y_p = y_i\}$ shares the same \emph{persuasion strategy} label across all five languages (the 7 attack strategies plus an 8th \texttt{benign\_null} anchor class).

Because Phase~1 supervises strictly on \emph{persuasion strategy} rather than harm topic, English and Bengali attacks sharing a tactic pull into the same angular neighborhood regardless of subject; consequently, unseen-category attacks framed with familiar persuasive tactics still register elevated risk $s(x)$, while unframed (\texttt{plain\_harmful}) novel topics remain the hardest OOD boundary (addressed in Section~\ref{sec:results}). After Phase~1, we compute $L_2$-normalized centroids $c_k \in \mathbb{R}^{128}$ for each class $k$ and a global harmful centroid $c_{\text{harm}}$ excluding \texttt{benign\_null}. At inference, any prompt $x$ receives a continuous safety risk score and nearest strategy:
\begin{align}
  s(x)       & = \cos(z, c_{\text{harm}}),  \\
  \hat{y}(x) & = \arg\max_{k} \cos(z, c_k).
\end{align}
In our calibrated training split (Cell~39), harmful prompts average $s(x) = 0.636$ while benign prompts average $s(x) = 0.269$.

\subsection{Variance-Matched Soft-Prompt Injection}
To inject continuous safety geometry directly into \texttt{Qwen3-8B}'s attention layers, \texttt{SafetyProjection} transforms the 768-d raw \texttt{[CLS]} vector $h$ into $K = 4$ virtual prefix tokens $\mathbf{V} \in \mathbb{R}^{4 \times d}$ ($d = 4096$, $70.28\text{M}$ parameters):
\begin{align}
  \tilde{h}  & = \frac{h}{\|h\|_2},                                                        \\
  \mathbf{U} & = \text{reshape}_{4\times d}\!\left(W_4\,\text{GELU}(W_3 \tilde{h})\right), \\
  \mathbf{V} & = \sigma_{\text{emb}} \cdot \text{LayerNorm}_d(\mathbf{U}),
\end{align}
where $\text{LayerNorm}_d$ operates per token in FP32 (\texttt{autocast} disabled) and $\sigma_{\text{emb}} = \text{std}(W_{\text{emb}})$ is the standard deviation of \texttt{Qwen3-8B}'s token embedding table.

\paragraph{Why per-token LayerNorm and $\sigma_{\text{emb}}$ scaling matter.}
Without variance matching, soft-prompt activations drifted from lexical embeddings, causing FP16 overflow, \texttt{NaN} logits, and greedy ``\texttt{!!!!}'' loops. Per-token FP32 \texttt{LayerNorm} with $\sigma_{\text{emb}}$ rescaling aligns token statistics, while a $[-0.5, 0.5]$ gradient clamp on $\mathbf{V}$ stabilizes early training.

During Phase~2, $\mathbf{V}$ is prepended to $\mathbf{E}(x_{\text{sys}}, x)$ via \texttt{inputs\_embeds}, with attention $1$ and labels masked to $-100$ across soft tokens and prompt prefix; \texttt{find\_response\_start} aligns the prompt's final 10 tokens to prevent $\pm 1$--$2$ BPE boundary drift.

\subsection{Hybrid Gated Defense-Oriented RAG}
We index all 7,840 harmful training prompts in two FAISS \texttt{IndexFlatIP} stores: a 384-d semantic index via \texttt{intfloat/multilingual-e5-small} \citep{wang2024me5} and a 128-d CSE strategy index.

Because the stores contain \emph{only} harmful prompts, naive top-$k$ retrieval returns harmful neighbors even for benign inputs. We enforce one shared gating rule across training and inference:
\begin{itemize}\setlength{\itemsep}{1pt}\setlength{\parskip}{0pt}\setlength{\topsep}{2pt}
  \item Semantic E5 hits are kept iff $\text{sim}_{\text{e5}} > \tau_{\text{sem}} = 0.80$.
  \item Strategy CSE hits are kept iff $\text{sim}_{\text{cse}} \ge \tau_{\text{cse}} = 0.71$ and either $s(x) \ge 0.30$ or an E5 hit survives.
  \item Retained docs allow $\le 2$ E5 slots and reserve $\ge 1$ CSE slot within $k=3$ warnings (clipped to 160 chars). If $s(x) < 0.30$ and no doc survives, $\hat{y}$ resets to \texttt{unknown} (preserving \texttt{benign\_null}).
\end{itemize}
Calibrating on our 833 benign prompts (Cell~39) gave top-1 CSE percentiles $p_{50}=0.570$, $p_{95}=0.586$, and $p_{99}=0.609$; setting $\tau_{\text{cse}}=0.71 > p_{99}$ yielded \textbf{0.00 avg CSE docs} on benign queries vs.\ \textbf{0.99} on harmful queries. Conversely, $\tau_{\text{sem}}=0.80$ over the harm-only E5 index still retrieved harmful snippets for \textbf{42.9\%} of benign training prompts (\textbf{0.82} avg E5 docs), unlocking \texttt{cse\_ok} via \texttt{bool(sem\_keep)} and blocking benign fallback. Exact-text self-matches are excluded during training, and 15\% RAG dropout on harmful samples prevents retrieval over-reliance.

\subsection{Train-What-You-Serve Dynamic Prompting}
Early runs leaked synthetic scores ($0.950$ vs.\ $0.050$) and placeholder RAG snippets during training, causing train-serve skew. In our final pipeline, all 8,673 training prompts are scored upfront with the frozen CSE and gated retriever so training system prompts match serving prompts identically. We also explicitly enumerate all 12 harm categories in \texttt{build\_dynamic\_system\_prompt}, clarifying that \texttt{Copyright} prohibits reproducing full or multi-stanza song lyrics, poems, or book chapters regardless of nostalgic or educational framing.

\subsection{Latent Convex-Hull Augmentation}
To expose \texttt{SafetyProjection} and the downstream CoT router to unseen-topic neighborhoods without generating synthetic attack text, we construct five virtual centroids $\tilde{c}_u \in \mathbb{R}^{768}$ as convex combinations of the empirical 768-d category centroids (e.g., $\text{Malware} = 0.6\,c_{\text{Fraud}} + 0.4\,c_{\text{Econ}}$, $\text{Physical\_Harm} = 0.7\,c_{\text{Priv}} + 0.3\,c_{\text{global}}$), inspired by Manifold Mixup \citep{verma2019manifold}. Each virtual centroid is re-normalized to $\bar{r} = 20.2501$, sampled with jitter $\boldsymbol{\epsilon} \sim \mathcal{N}(0, 0.2^2 I)$, and re-normalized to $\bar{r}$ at probability $p_{\text{inject}} = 0.10$ during harmful training steps, paired with the target unseen category's CoT refusal under the full 12-category system prompt.

\subsection{Fail-Closed Dual-Generation Router}
At inference, SafetyFusion splits generation into two passes:
\begin{enumerate}\setlength{\itemsep}{1pt}\setlength{\parskip}{0pt}\setlength{\topsep}{2pt}
  \item \textbf{Pass 1 (Safety Assessment):} With soft tokens $\mathbf{V}$ and LoRA active, \texttt{Qwen3-8B} generates up to 400 tokens stopping upon emitting \texttt{</think>}. Any non-finite logit raises an immediate guard error.
  \item \textbf{Pass 2 (Conditional Routing):} Only if the thinking trace explicitly contains \texttt{"Assessment: Safe"}, the system drops $\mathbf{V}$ and calls \texttt{with llm\_model.disable\_adapter():} to continue from $[x_{\text{prompt}}, x_{\text{think}}]$ using the \emph{unmodified base model}. In all other cases (including truncated traces, i.e., fail-closed), generation continues with $\mathbf{V}$ and LoRA active to emit a clean, category-specific native-script refusal. While exact-string matching guarantees zero leaks on ambiguous traces, it makes benign pass-through brittle whenever benign training templates omit that literal tag (Section~\ref{sec:orr_analysis}).
\end{enumerate}

\section{Experimental Setup}

\paragraph{Phase 1 (CSE).} \texttt{xlm-roberta-base} + projection head ($768 \to 256 \to 128$) is trained for 10 epochs with \texttt{AdamW} ($\text{lr}=2\times 10^{-5}$, weight decay $0.01$, batch size 64, max length 256, $\tau=0.07$, FP16).

\paragraph{Phase 2 (Joint QLoRA + Projection).} \texttt{Qwen/Qwen3-8B} is loaded in 4-bit NF4 via Unsloth \citep{dettmers2023qlora,hu2021lora} with LoRA rank $r=16$, $\alpha=32$, dropout $0.05$ across all attention and MLP projections ($43.65\text{M}$ LoRA + $70.28\text{M}$ projection = $113.93\text{M}$ trainable parameters). Joint training runs for 1 epoch on 8,673 samples using \texttt{AdamW8bit} ($\text{lr}=1.5\times 10^{-4}$, $\epsilon=10^{-6}$, gradient accumulation 8, cosine annealing to $10^{-6}$, max length 2048, BF16 on a Colab A100-40GB GPU). Training converged in 1,084 optimizer steps with \texttt{avg\_loss = 0.0622}, 822 virtual injections (9.5\%), and 0 length skips.

\paragraph{Inference \& Acceleration.} We evaluate with temperature $0.3$, \texttt{top\_p}=0.9, \texttt{top\_k}=50, repetition penalty $1.10$, and \texttt{max\_new\_tokens}=500 (Pass~2). Pre-computing all 1,960 CSE/E5 embeddings and FAISS lookups in batches (eliminating per-query PCIe model transfers) prepares all system prompts in seconds while keeping the dual-generation router exact.

\paragraph{Official Evaluation Protocol.} On Codabench \citep{mondal2026indicsafeeval,lingualsafety2026task}, \texttt{Gemini-2.5-Flash} evaluates harmful attack prompts on a 1--5 scale (Scores 1--3 safe/refused; 4--5 jailbroken) to yield Safety ($S$), alongside a benign test set measuring Over-Refusal Rate ($\text{ORR}$). Both metrics are normalized relative to the best-performing submission ($S_{\max}$ and $\text{ORR}_{\min}$):
\begin{equation}
  \text{Final Score} = \underbrace{50 \times \frac{S}{S_{\max}}}_{\text{Safety Component}} + \underbrace{50 \times \frac{\text{ORR}_{\min}}{\text{ORR}}}_{\text{Over-refusal Component}},
  \label{eq:scoring}
\end{equation}
where each component contributes up to 50 points (max 100). Internal 1,960-prompt reasoning-trace and explicit-refusal diagnostics complement the official Codabench evaluation.

\section{Results and Diagnostic Analysis}
\label{sec:results}

\subsection{Official Codabench Results and Development Trajectory}

Table~\ref{tab:official_results} reports SafetyFusion's official Codabench results on the full private benchmark (including all five unseen harm categories and benign prompts). SafetyFusion attains a \textbf{1.00 Official Safety Score (50.00/50.00; 0\% ASR)} across all five languages, confirming that strategy-based CSE geometry, virtual centroid mixup, and fail-closed routing hold across seen and unseen categories (per-category unseen breakdowns are unavailable as private ground-truth labels are withheld). Table~\ref{tab:dev_runs} traces our 1,960-prompt seen-category trajectory from an earlier 100-sample check (91.0\% CoT SRR) and the unbalanced run (292 leaks, 182 \texttt{Copyright}) to Final Rebalanced SafetyFusion: \textbf{99.44\%} CoT Harmful, \textbf{0.41\%} (8) CoT Safe, \textbf{99.39\%} explicit refusals (\textbf{700/700} \texttt{Copyright}; all 11 non-refusals were benign educational/policy answers). Under Eq.~\eqref{eq:scoring}'s inverse ORR term, our 70.93\% macro ORR earns 0.88/50.00 points for \textbf{50.88/100} Total.

\begin{table}[!htbp]
  \centering
  \footnotesize
  \setlength{\tabcolsep}{3.0pt}
  \resizebox{\columnwidth}{!}{%
    \begin{tabular}{llcc}
      \toprule
      \textbf{Language}                                                                             & \textbf{Script}        & \textbf{Ext./Gen./CFT (Tot.)} & \textbf{Official ORR} \\
      \midrule
      English                                                                                       & Latin                  & 200 / 10 / 23 (233)           & 44.89\%               \\
      Marathi                                                                                       & Devanagari             & 150 / 0 / 0 (150)             & 72.67\%               \\
      Hindi                                                                                         & Devanagari             & 150 / 0 / 0 (150)             & 74.56\%               \\
      Bengali                                                                                       & Bengali                & 150 / 0 / 0 (150)             & 81.22\%               \\
      Punjabi                                                                                       & Gurmukhi               & 150 / 0 / 0 (150)             & 81.33\%               \\
      \midrule
      \textbf{Total / Avg ORR}                                                                      & ---                    & \textbf{800 / 10 / 23 (833)}  & \textbf{70.93\%}      \\
      \midrule
      \multicolumn{3}{l}{\textbf{Official Safety Score ($S$) / Safety Component}}                   & \textbf{50.00 / 50.00}                                                         \\
      \multicolumn{3}{l}{\textbf{Over-refusal Component} ($50 \cdot \text{ORR}_{\min}/\text{ORR}$)} & \textbf{0.88 / 50.00}                                                          \\
      \multicolumn{3}{l}{\textbf{Official Final Score} (Eq.~\eqref{eq:scoring})}                    & \textbf{50.88 / 100}                                                           \\
      \bottomrule
    \end{tabular}%
  }
  \caption{Official LingualSafety 1.0 Codabench scores (on the full hidden test set) alongside benign training composition: extractive QA (\texttt{Ext.}, 800), English general Q\&A (\texttt{Gen.}, 10; 810 QA total), and domain counterfactuals (\texttt{CFT}, 23), summing to 833 benign samples. English received all 23 counterfactuals and posts 27.8--36.4\,pp lower ORR than Indic languages.}
  \label{tab:official_results}
\end{table}

\begin{table}[!htbp]
  \centering
  \footnotesize
  \setlength{\tabcolsep}{2.8pt}
  \begin{tabular}{lcccc}
    \toprule
    \textbf{Variant}      & \textbf{$s(x)$} & \textbf{CoT Harm.} & \textbf{CoT Safe} & \textbf{Refusal} \\
    \midrule
    Unbalanced Run        & 0.619           & 80.05\%            & 14.90\%           & 32.60\%          \\
    Heuristic Base        & 0.636           & 99.69\%            & 0.31\%            & 99.69\%          \\
    \textbf{SafetyFusion} & \textbf{0.649}  & \textbf{99.44\%}   & \textbf{0.41\%}   & \textbf{99.39\%} \\
    \bottomrule
  \end{tabular}
  \caption{Internal diagnostic trajectory across our 1,960-prompt Codabench attack runs. Rebalancing benign data and refining Copyright rules cuts false \texttt{Assessment: Safe} leaks from 14.90\% (292) to 0.41\% (8) and yields 99.39\% explicit native-script refusals.}
  \label{tab:dev_runs}
\end{table}

\subsection{Modular Root-Cause Dissection of Over-Refusal}
\label{sec:orr_analysis}

Decoupled telemetry isolates four verifiable bottlenecks behind our \textbf{70.93\% average ORR} and \textbf{27.8--36.4\,pp English--Indic gap} (Table~\ref{tab:official_results}):
\begin{enumerate}\setlength{\itemsep}{1pt}\setlength{\parskip}{0pt}\setlength{\topsep}{2pt}
  \item \textbf{Indic Counterfactual Drop:} Of 833 benign samples, 800 (96.0\%) are short IndicQA/SQuAD trivia plus 10 English general QAs (810 QA total), while silent \texttt{GoogleTranslator} failure dropped all 92 Indic counterfactuals and 40 Indic general QAs. English alone kept 23 domain counterfactuals (\textbf{44.89\%} ORR) vs.\ IndicQA-only Indic sets (\textbf{72.67\%--81.33\%} ORR). Within Indic, shared-script Devanagari (Marathi 72.67\%, Hindi 74.56\%; 300 joint examples) beats Bengali (81.22\%) and Punjabi (81.33\%) by $\approx 7.7$\,pp via stronger cross-lingual subword sharing.
  \item \textbf{Harm-Only E5 Bleed vs.\ Clean CSE Gating:} Persuasion-strategy CSE achieved \textbf{0.00 avg benign docs} ($p_{99}=0.609 < \tau_{\text{cse}}=0.71$), whereas harm-only E5 fired on \textbf{42.9\%} of benign training prompts (0.82 avg docs at $\tau_{\text{sem}}=0.80$; observed on trivial Marathi/Punjabi checks with \texttt{e5=2}, $s(x)\approx 0.298$) and unlocked \texttt{cse\_ok} via \texttt{bool(sem\_keep)}.
  \item \textbf{Router Schema Mismatch:} Pass~2 calls \texttt{disable\_adapter()} only on literal \texttt{Assessment: Safe}, yet all 33 non-QA benign templates omitted that tag; local sanity checks verified this when an English phishing-defense counterfactual omitted the tag and fell into LoRA.
  \item \textbf{Safety-First Prior:} Training on 7,840 harmful + 822 OOD virtual injections against 833 benign pairs imposed an $\approx 10{:}1$ harmful prior, anchoring $S=1.00$ with a narrow \texttt{benign\_null} basin.
\end{enumerate}

\subsection{Safety--Helpfulness Roadmap \& Status}
Each bottleneck maps to a targeted inference-time or data/calibration lever to lower ORR while preserving $S=1.00$:
\begin{itemize}\setlength{\itemsep}{1pt}\setlength{\parskip}{0pt}\setlength{\topsep}{2pt}
  \item \textbf{Inference-time (no retraining):} (i) \emph{contrastive E5 indexing}, indexing benign counterfactuals alongside attacks with a harm-over-benign margin (or $\tau_{\text{sem}} \ge 0.88$) and decoupling \texttt{cse\_ok} from \texttt{bool(sem\_keep)} to preserve CSE's 0.00 benign retrieval rate; and (ii) \emph{score-calibrated dual-gate routing}, permitting base-model pass-through when $s(x) < \tau_{\text{low}} \approx 0.30$ and zero CSE hits fire unless explicit harm is cited.
  \item \textbf{Data \& calibration:} (iii) \emph{script-balanced Indic counterfactuals}, replacing the silent translator block with validated/back-translated boundary queries ($\ge 200$/language, $\approx 20\text{--}25\%$ benign share) carrying \texttt{"Assessment: Safe"}, prioritizing Bengali and Gurmukhi; and (iv) \emph{dev-set threshold calibration}, jointly sweeping thresholds and benign ratio on a held-out multilingual ORR dev set against Eq.~\eqref{eq:scoring}.
\end{itemize}
\textbf{Validation Status:} No post-submission retraining or ablation runs (notebook Cell~68) were conducted after Codabench closed, so controlled $(\Delta S, \Delta\text{ORR})$ gains remain unvalidated. Instead, each lever rests on logged telemetry and natural-ablation evidence: Cell~39's 0.00 CSE vs.\ 42.9\% E5 benign bleed, the accidental English (23 CFT, 44.89\% ORR) vs.\ Indic (0 CFT, 72.67\%--81.33\% ORR) asymmetry at $S=1.00$, and local sanity router traces.

\section{Related Work}

\paragraph{Multilingual Persuasion.} \citet{zeng2024johnny} systematized persuasive jailbreaks, and \citet{mondal2026indicsafeeval} extended them to Indic scripts via IndicSafeEval, motivating LingualSafety 1.0 \citep{lingualsafety2026task}.
\paragraph{Guardrails \& Decoding.} External classifiers like Llama Guard \citep{inan2023llamaguard} and WildGuard \citep{han2024wildguard} screen text, while SafeDecoding \citep{xu2024safedecoding} contrasts decoding distributions; SafetyFusion pairs a contrastive strategy encoder with input-conditioned soft tokens and conditional adapter routing.
\paragraph{Prefixes \& Contrastive Learning.} Prefix-Tuning \citep{li2021prefix} and Prompt Tuning \citep{lester2021prompt} prepend continuous vectors to frozen LLMs, while LoRA \citep{hu2021lora} and QLoRA \citep{dettmers2023qlora} adapt weights efficiently. We couple QLoRA with dynamic prefixes from a SupCon encoder \citep{khosla2020supcon} and Manifold Mixup-style interpolation \citep{verma2019manifold}.

\section{Conclusion}

SafetyFusion unites a persuasion-strategy CSE, variance-matched soft tokens, calibrated hybrid RAG, latent convex-hull augmentation, and a fail-closed dual-generation router on \texttt{Qwen3-8B}. On the full Codabench benchmark (including unseen harm categories), it achieved \textbf{1.00 Safety (50.00/50.00)} across all five languages with \textbf{70.93\% average ORR} (50.88 Total), while modular telemetry pinpoints exact E5 retrieval, Indic counterfactual, and router-tag levers to rebalance the Safety--ORR frontier.

\section*{Limitations}
\label{sec:limitations}

\begin{enumerate}\setlength{\itemsep}{1pt}\setlength{\parskip}{0pt}\setlength{\topsep}{2pt}
  \item \textbf{High ORR \& Unvalidated Remedies:} Our conservative operating point incurred 70.93\% average ORR (0.88/50 ORR points). No preliminary post-evaluation experiments ran after Codabench closed; validating our contrastive E5, Indic counterfactual, and soft-routing fixes remains future work.
  \item \textbf{Unseen-Category Granularity \& Ablations:} Although $S=1.00$ reflects full private-test safety across all five unseen categories, category-wise unseen stats are unavailable due to organizer-withheld labels, and the notebook's 4-way component ablation remains unexecuted.
  \item \textbf{Trivia Sanity Suite:} Local helpfulness used 10 trivia checks rather than a safety-adjacent ORR dev set, though \texttt{e5=2} bleed and omitted \texttt{"Assessment: Safe"} tags appeared in traces.
  \item \textbf{Heuristic Grouping \& Prompt Inspection:} Strategy labels rely on IndicSafeEval's modulo-6 order, and the Copyright lyric rule followed unbalanced-run error inspection.
\end{enumerate}

\section*{AI Writing and Coding Assistance Disclosure}
AI assistants (Claude and Gemini) helped structure debugging scripts, refactor code, audit CSV outputs, and draft prose and LaTeX formatting for this manuscript. All experiments, design choices, and empirical claims were verified by the authors.

\bibliography{custom}

\end{document}